%% file: main.tex
\documentclass[conference]{IEEEtran}
\usepackage{times,microtype}
\usepackage{algorithm}
\usepackage{algpseudocode,colortbl}
\usepackage[numbers]{natbib}
\usepackage{amsmath,amssymb,graphicx,booktabs,balance}
\usepackage{xcolor,eso-pic}
\definecolor{HeaderRule}{HTML}{505054}
\newcommand{\institutionheader}{%
  \AddToShipoutPictureFG*{\AtPageUpperLeft{%
    \setlength{\unitlength}{1pt}%
    \put(\LenToUnit{\dimexpr1in+\oddsidemargin\relax},-39)%
      {\includegraphics[height=26pt]{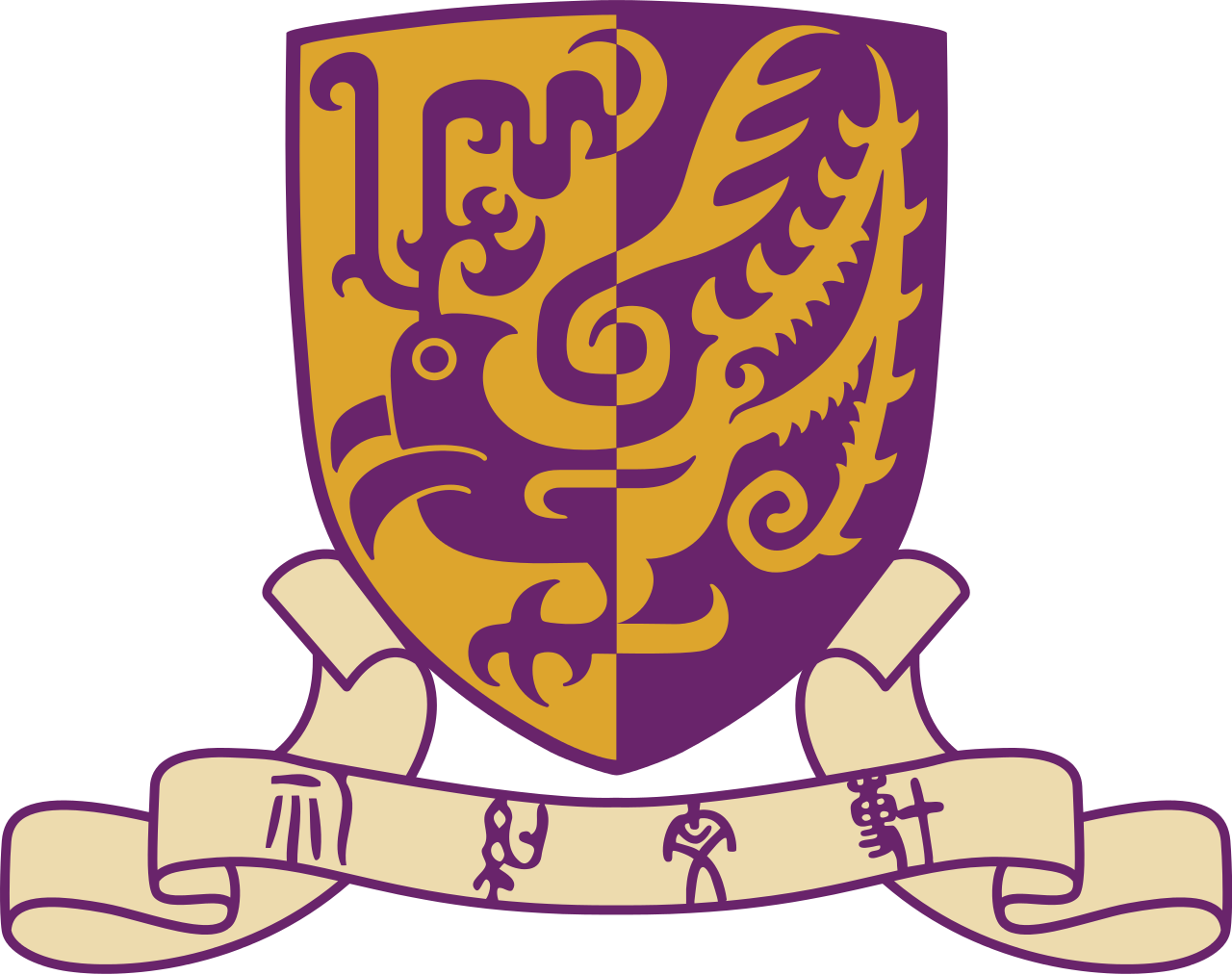}}%
    \put(\LenToUnit{\dimexpr1in+\oddsidemargin+44pt\relax},-38)%
      {\includegraphics[height=24pt]{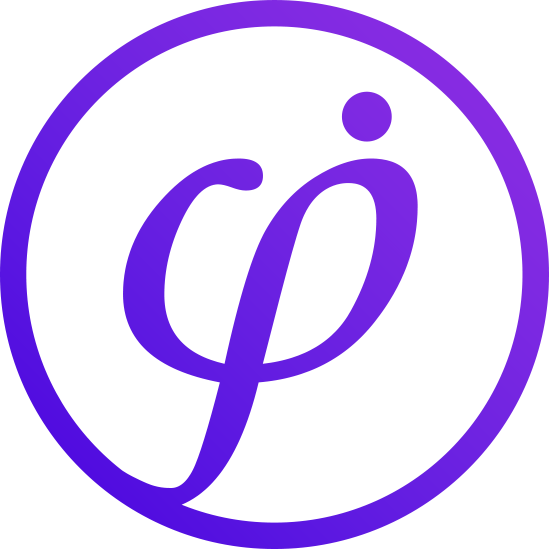}}%
    \put(\LenToUnit{\dimexpr1in+\oddsidemargin\relax},-46)%
      {\color{HeaderRule}\rule{\textwidth}{0.4pt}}%
  }}}
\usepackage[bookmarks=true,hidelinks]{hyperref}
\hypersetup{pdftitle={SteeringRSI: Self-Improving Steering for Persistent Deployment of Generalist Robot Policies},pdfauthor={Zhuo Li, Zheng Sun, Dijia Zhan, Zhihao Li, Yiming Chen, Dianxi Li, Zhipeng Dong, Fei Chen},pdfsubject={Robot policy steering}}
\newcommand{\affmark}[1]{\ensuremath{{}^{#1}}}
\begin{document}
\title{\sffamily\bfseries\fontsize{19}{22}\selectfont
  SteeringRSI: Self-Improving Steering\\
  for Persistent Deployment of Generalist Robot Policies}
\author{%
  \IEEEauthorblockN{%
    Zhuo Li\affmark{1,3,*}\qquad Zheng Sun\affmark{1,*}\qquad
    Dijia Zhan\affmark{2,3,*}\qquad Zhihao Li\affmark{1,*}\\[2pt]
    Yiming Chen\affmark{1,3}\qquad Dianxi Li\affmark{1,3}\qquad
    Zhipeng Dong\affmark{3}\qquad Fei Chen\affmark{1,3,4,\ddagger}}
  \IEEEauthorblockA{%
    \affmark{1}The Chinese University of Hong Kong\qquad
    \affmark{2}South China University of Technology\\
    \affmark{3}\(\Phi\)-Institute\qquad
    \affmark{4}Shenzhen Loop Area Institute\\[2pt]
    {\small \affmark{*}Equal contribution\qquad \affmark{\ddagger}Corresponding author}\\[2pt]
    {\small Project page: \urlstyle{same}\url{https://rip4kobe.github.io/SteeringRSI/}}}}
\institutionheader
\maketitle
\input{opening}
\input{method}
\input{experiments}
\bibliographystyle{plainnat}
\bibliography{refs}
\end{document}

%% file: opening.tex
\begin{abstract}
Inference-time steering adapts pretrained generalist robot policies to deployment tasks by evaluating and refining candidate actions before execution. However, existing methods typically adapt independently to each deployment and incur the adaptation cost again when similar deployment conditions arise. We introduce SteeringRSI, an agentic self-improving system that turns independent adaptation experience into steering skills that robots can reuse for subsequent deployments. SteeringRSI adapts a frozen generalist policy through three levels of evolution. It first steers the policy toward the task objective through action evolution, then uses execution feedback to improve the current steering strategy, and finally distills the resulting steering knowledge into reusable skills. Our evaluation spans two simulation benchmarks (LIBERO-Pro and RoboDojo) and two physical platforms. In simulation, SteeringRSI achieved the highest average task success among the evaluated methods for each of the three frozen policies. With inherited steering skills, it completed held-out tasks before any target-task strategy update. On physical robots, zero-shot success was higher with simulation-derived skills than with an empty library for both tasks on both platforms. Overall, SteeringRSI enables steering across deployments and takes a step toward the long-term use of generalist robot policies.
\end{abstract}
\IEEEpeerreviewmaketitle

\section{Introduction}
Generalist robot policies acquire extensive manipulation priors through large-scale pretraining \citep{openvla,pi,dreamzero,vpp}. Despite these advances, the performance of pretrained policies often degrades when deployment task requirements are misaligned with their learned priors. Fine-tuning can adapt a pretrained policy to deployment requirements, but it requires additional data collection and can compromise policy generalization \citep{pilot,retain}.

Inference-time steering offers an alternative solution for adapting the pre-trained policy without fine-tuning \citep{pilot,rover,vls,dsrl}. It evaluates or refines action candidates to better match task requirements before execution. Recent work has largely focused on \emph{independent-deployment adaptation}, where the robot refines action candidates within an individual deployment. This improves policy performance on the current task, but the robot incurs the adaptation cost again when a similar task arises. Long-term use of generalist robot policies, however, requires \emph{persistent deployment adaptation}: the same robot performs a sequence of tasks, and experience from the current deployment should help it adapt more efficiently to subsequent tasks.

\begin{figure}[t]
\centering
\includegraphics[width=\columnwidth]{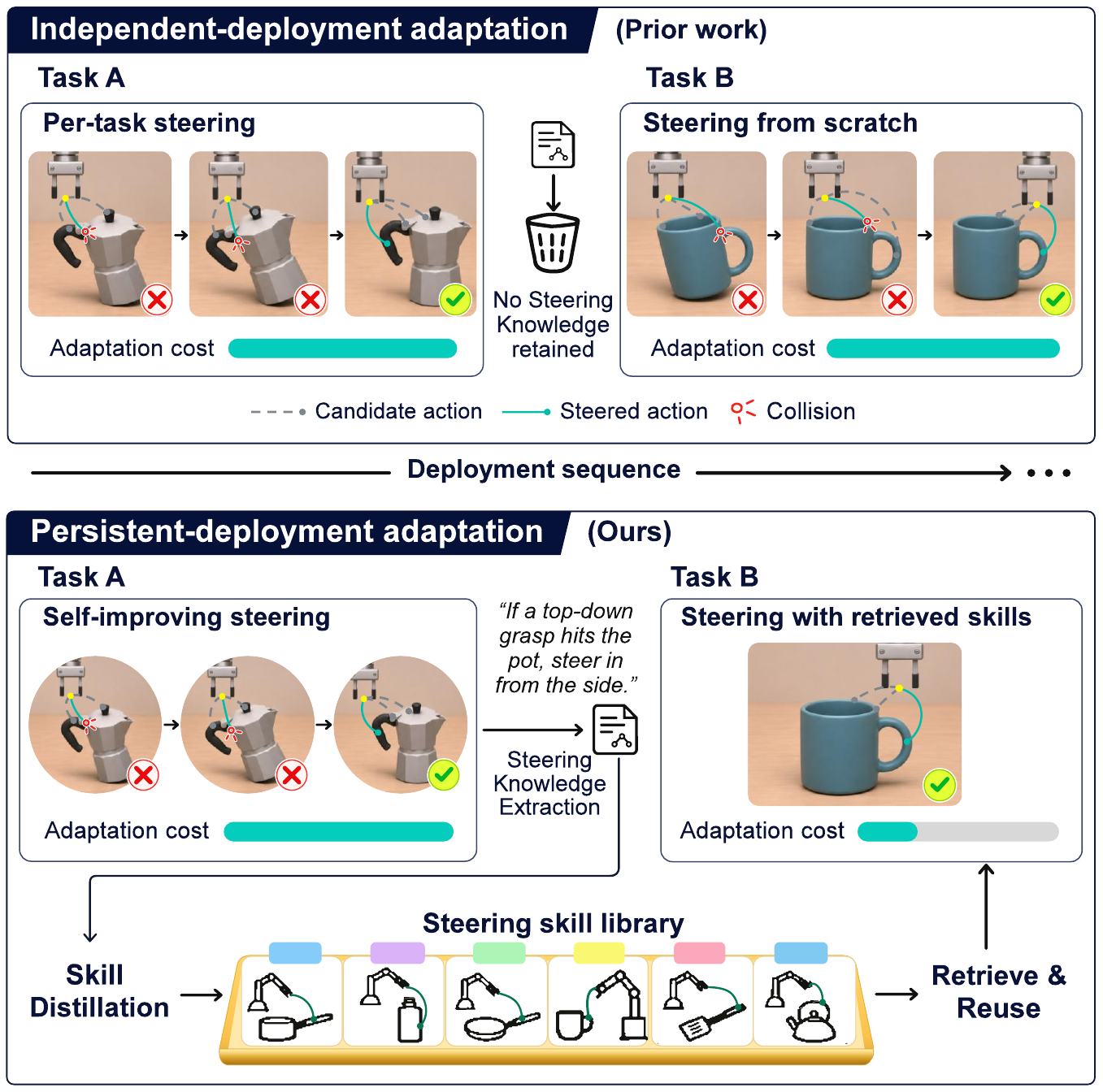}
\caption{Prior methods adapt pretrained generalist policies separately for each task (top). We propose SteeringRSI (bottom), a self-improving system that distills deployment experience into reusable steering skills, giving new tasks a better starting strategy and reducing repeated adaptation.}
\label{fig:paradigm}
\end{figure}
\input{system-figure}

This motivates a central question of our work: \emph{Can a robot improve its own steering during the current deployment and discover skills that transfer to subsequent tasks?}

Our key insight is that persistent deployment adaptation can be viewed as a continual process of acquiring and accumulating steering knowledge. Based on this insight, we introduce \textbf{SteeringRSI}, a self-improving steering framework that distills knowledge gained during adaptation into reusable steering skills for persistent deployment. Specifically, SteeringRSI adapts a frozen policy through three levels of evolution. \emph{(1) Action evolution.} Within each action chunk, it employs Evolutionary Steering (ES) to evolve action candidates from the frozen policy to meet current task requirements. \emph{(2) Steering evolution.} Across rollouts of a task, it uses deployment feedback to improve the steering strategy and extract steering knowledge linking effective strategy revisions to specific physical conditions. \emph{(3) Skill evolution.} Across tasks, SteeringRSI distills this knowledge into reusable steering skills for efficient adaptation in subsequent deployments. In summary, we shift the focus from optimizing steering operators for individual deployments~\citep{rover,pilot,vls} to developing a persistent-deployment steering system for the long-term use of generalist robot policies.

The contribution of our work is threefold. \textit{(1)} We introduce SteeringRSI, a self-improving steering system that enables persistent deployment of pretrained generalist robot policies. \textit{(2)} We develop a three-level evolution mechanism that accumulates reusable steering skills by linking action search, strategy revision across rollouts, and skill transfer across tasks. \textit{(3)} We evaluate SteeringRSI across three frozen policies in simulation and two robot platforms in the real world. SteeringRSI achieves the highest average simulation success for each policy. On hardware, both robots complete more trials of each task with simulation-derived steering skills than with an empty library.

\section{Related Work}
\textit{Inference-time steering of robot policies.}
Recent work on inference-time adaptation of robot policies follows three main paradigms \citep{vital}. \emph{(1) Sample-then-verify.} RoVer ranks candidate actions with a learned reward model \citep{rover}. FOREWARN uses a vision-language model to evaluate the outcomes that a world model predicts for candidate plans \citep{forewarn}. \emph{(2) Noise-space optimization.} DSRL uses reinforcement learning to choose the input noise for a frozen diffusion policy, thereby steering the actions it generates \citep{dsrl}. \emph{(3) Classifier-based guidance.} DynaGuide steers denoising with gradients through a dynamics model \citep{dynaguide}, while VLS uses gradients of trajectory rewards generated by a vision-language model \citep{vls}. These methods primarily improve action selection for the current task. SteeringRSI instead distills knowledge gained from deployment experience into steering skills that the robot can reuse to adapt more efficiently to later tasks.

\textit{Agentic robot RSI.}
In embodied recursive self-improvement (RSI), an agent iteratively revises and tests control programs or strategies using robot execution feedback. Two lines of work differ in what the agent revises. In code RSI, ASPIRE refines control programs and distills reusable skills \citep{aspire}, while RAX synthesizes robot control code through online exploration \citep{rax}. In harness RSI, Zetta evolves runtime critics and recovery skills around a frozen policy \citep{zetta}, while HarnessPAI revises the program that coordinates action primitives across rollouts \citep{harness}. SteeringRSI belongs to the harness RSI family. In contrast to harnesses that invoke auxiliary action primitives, SteeringRSI draws every action from a frozen generalist robot policy and uses steering to explore its pretrained action distribution. We argue that large-scale pretraining already endows the policy with a broad repertoire of manipulation behaviors. Steering provides a unified interface through which a generalist agent can learn when to favor each behavior as deployment conditions change.

%% file: system-figure.tex
\begin{figure*}[t]
\centering
\begingroup
\makeatletter
\let\Gread@transgrouptrue\Gread@transgroupfalse
\makeatother
\includegraphics[width=\textwidth]{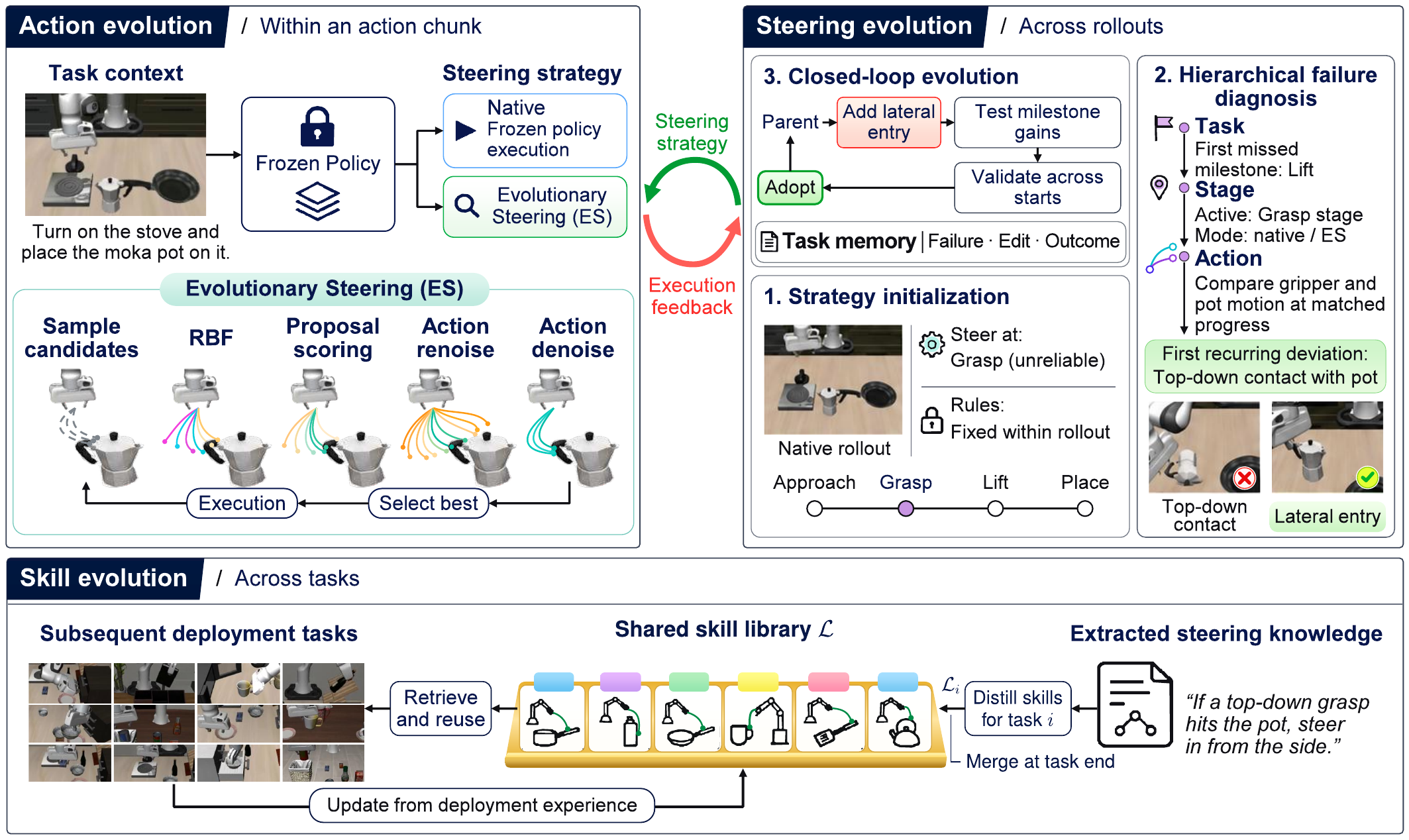}
\endgroup
\caption{SteeringRSI adapts a frozen policy for persistent deployment at three levels. \emph{Action evolution (top left).} Within each action chunk, Evolutionary Steering refines candidates toward the task objective. \emph{Steering evolution (top right).} Across rollouts, SteeringRSI uses execution feedback to link effective strategy revisions to specific physical conditions. \emph{Skill evolution (bottom).} SteeringRSI distills verified revisions into task-specific sets of skills $\mathcal L_i$ and merges them into the shared library $\mathcal L$ for retrieval on later tasks.}
\label{fig:system}
\end{figure*}

%% file: method.tex
\section{Method}\label{sec:method}
\subsection{Problem Formulation}
We formalize \emph{persistent-deployment adaptation} as sequentially steering a frozen generalist robot policy $\pi_{\theta_0}$ across $N$ tasks. The objective is to maximize expected task success across deployments.

\begin{equation}\label{eq:objective}
\mathcal H^\star \in
\operatorname*{arg\,max}_{\mathcal H}
\frac{1}{N}\sum_{i=1}^{N}
\mathbb E\!\left[S_{g_i}\!\left(\pi_{\theta_0},P_i^{\mathcal H}\right)\right].
\end{equation}

$S_{g_i}$ indicates task success under the \emph{steering strategy} $P_i^{\mathcal H}$, which determines when to steer, how to score candidates, and when to advance stages. SteeringRSI addresses this problem through three levels of evolution. \emph{Within rollouts}, Evolutionary Steering optimizes candidate actions for the current stage (Sec.~\ref{sec:action}). \emph{Across rollouts}, SteeringRSI revises the strategy and extracts steering knowledge from execution-verified improvements (Sec.~\ref{sec:evolve}). \emph{Across tasks}, it distills this knowledge into skills for subsequent deployments (Sec.~\ref{sec:skill}).

\subsection{Action Evolution}\label{sec:action}
During persistent deployment, distribution shifts may prevent the pretrained policy from generating any candidate action aligned with the task context. To this end, we propose \emph{Evolutionary Steering} (ES), which not only selects but also evolves action candidates toward a task-aligned distribution, enabling policy steering even when initial proposals are suboptimal or infeasible.

\textit{Sample initial candidates.} Given task context $c_t$ (observation and instruction), the frozen policy's sampler $G_{\theta_0,h}$ maps a batch at noise depth $h$ to action candidates. From initial noise $Z_t$ at full depth $h_0$, it jointly generates $M$ candidates,
\begin{equation}\label{eq:init}
A_t^0=(a_{t,i}^0)_{i=1}^{M}=G_{\theta_0,h_0}(Z_t;c_t,U).
\end{equation}
A radial basis function (RBF) repulsion term $U$ separates nearby candidates early in sampling to preserve diversity \citep{vls}.

\textit{Evolve action candidates.} At stage $s$, ES scores candidates with the steering reward $R_s$ and samples parents with replacement, favoring higher scores. A diffusion head adds noise to depth $h_k$ and denoises each parent~\citep{pilot}. A flow-matching head traces the frozen velocity field backward to $h_k$, perturbs the state, and integrates forward \citep{frs}. From the perturbed parents $\bar E_t^k$, the frozen sampler generates offspring,
\begin{equation}\label{eq:offspring}
\widetilde A_t^k=G_{\theta_0,h_k}(\bar E_t^k;c_t,U_k).
\end{equation}
ES rescores the offspring and carries the best candidate seen so far into the next population $A_t^k$. Decreasing $h_k$ and using repulsion $U_k$ only in early generations keep later offspring close to their parents.

\textit{Select and execute.} After $K$ generations, ES selects the highest-scoring action chunk $a_t$ in $A_t^K$, executes its action prefix, and replans from the next observation.

\subsection{Steering Evolution}\label{sec:evolve}
We use deployment feedback from ES execution to refine the steering strategy across rollouts. For task $g_i$, the steering strategy $P_i^{\mathcal H}$ in Eq.~\eqref{eq:objective} consists of $S$ ordered stages,
\begin{equation}\label{eq:strategy}
P_i^{\mathcal H}=\big\langle(m_s,I_s,R_s,d_s,T_s,b_s)\big\rangle_{s=1}^{S}.
\end{equation}
At stage $s$, $m_s$ determines whether to use the native policy or ES, $I_s$ specifies the relevant keypoints, and $R_s$ scores the sampled action candidates. The condition $d_s$ determines whether the stage is complete. If the stage reaches its time limit $T_s$, $b_s$ determines whether to wait or advance. The steering strategy is evolved in three steps:

\textit{Strategy initialization.} Unsteered rollouts $D_i$ reveal which stages of $g_i$ the frozen policy completes and where it struggles. SteeringRSI uses these outcomes to initialize $P_i^{\mathcal H}$, choosing where and how to steer. The strategy stays fixed throughout each rollout.

\textit{Hierarchical failure diagnosis.} After each round of ES rollouts, SteeringRSI traces execution failures to steering decisions at three levels. At the task level, it groups failed rollouts by the first physical milestone they miss. At the stage level, it identifies the stage preceding that milestone and whether the native policy or ES controlled execution. At the action level, it compares successful and failed trajectories at matched progress within that stage, using gripper state and object motion around stage transitions to locate the earliest recurring deviation. This hierarchical diagnosis guides a local edit to the steering reward or transition rule in the parent strategy $P_{\rm par}$. For the resulting revision $P'$, SteeringRSI predicts which milestone $\delta$ more rollouts should reach.

\textit{Closed-loop evolution.} SteeringRSI compares $P'$ with its parent on identical starts and seeds. If more rollouts reach $\delta$, it tests $P'$ against the incumbent $P_i^{\mathcal H}$ on fresh starts and adopts it only if task performance also improves. Task memory $\mathcal M_i$ records each failure, proposed change, and measured outcome. SteeringRSI uses this memory to choose the next revision and extracts steering knowledge from verified improvements for cross-task reuse (Sec.~\ref{sec:skill}).

\subsection{Skill Evolution}\label{sec:skill}
Effective steering evolution reveals which strategy changes improve execution and under what physical conditions. SteeringRSI distills this knowledge into steering skills and can retrieve them when a subsequent task presents similar conditions.

\textit{Knowledge abstraction.} SteeringRSI first abstracts steering knowledge verified during steering evolution (Sec.~\ref{sec:evolve}) by replacing task-specific objects and keypoints with task-agnostic manipulation roles. It preserves the physical conditions under which this knowledge applies. A skill $k$ takes the form
\begin{equation}\label{eq:skill}
k=\big\langle \sigma_k,\ \chi_k,\ \mu_k,\ \mathcal T_k(\mathbf r),\ \mathcal E_k\big\rangle .
\end{equation}
Here, $\sigma_k$ identifies the failure, $\chi_k$ specifies the stage and physical conditions, and $\mu_k$ describes the change in guidance. The template $\mathcal T_k(\mathbf r)$ applies that change to the steering reward $R_s$, completion condition $d_s$, or mode $m_s$ in Eq.~\eqref{eq:strategy}. The parameters $\mathbf r$ identify object and keypoint roles.

\textit{Skill accumulation.} Let $\mathcal L_i$ denote the skills distilled from verified steering revisions on source task $g_i$. After each round, SteeringRSI adds the execution evidence for each skill $k$ to its evidence record $\mathcal E_k$. At the end of the task, it merges $\mathcal L_i$ into the shared skill library $\mathcal L$ for reuse in subsequent deployments.

\textit{Cross-task reuse.} On a new task, SteeringRSI retrieves skills from $\mathcal L$ whose stage and physical conditions match the current situation. When feedback is available, the observed failure narrows the selection. We bind the skill's roles to scene objects and keypoints and apply the resulting change to the current strategy.

\begin{algorithm}[H]
\caption{SteeringRSI}\label{alg:steeringrsi}
\footnotesize
\algrenewcommand\algorithmicindent{.9em}
\algrenewcommand\textproc{\textrm}
\begin{algorithmic}[1]
\Require Task $g_i$, frozen policy $\pi_{\theta_0}$, initial strategy $P_0$, skill library $\mathcal L$, task memory $\mathcal M_i=\varnothing$, rollout budget
\State $\mathcal L_i\gets\varnothing$
\State $P_i^{\mathcal H}\gets P_0$ \textbf{if} zero-shot \textbf{else} $\Call{Initialize}{g_i,D_i}$
\State \textbf{if} held out \textbf{then} $P_i^{\mathcal H}\gets\Call{Reuse}{\mathcal L,g_i,P_i^{\mathcal H}}$
\For{each rollout batch within budget}
  \For{each action chunk in the batch} \Comment{\textit{Action Evolution}}
    \State $a_t\gets \mathrm{ES}(c_t,s)$ \textbf{if} $m_s=\mathrm{ES}$ \textbf{else} $\Call{Sample}{\pi_{\theta_0},c_t}$
    \State \Call{ExecutePrefix}{$a_t$}\quad $s\gets\Call{UpdateStage}{s,d_s,T_s,b_s}$
  \EndFor
  \State \textbf{if} zero-shot \textbf{then break}
  \State $\mathit{failure}\gets\Call{Diagnose}{\text{batch}}$ \Comment{\textit{Steering Evolution}}
  \State $(P_{\rm par},P',\delta)\gets\Call{Revise}{P_i^{\mathcal H},\mathit{failure},\mathcal M_i}$
  \State $\mathit{accept}\gets\Call{MilestoneGain}{P',P_{\rm par},\delta}\ \land\ \Call{TaskGain}{P',P_i^{\mathcal H}}$
  \State \Call{Record}{$\mathcal M_i,\mathit{failure},P',\text{test outcomes}$}
  \State \textbf{if} $\mathit{accept}$ \textbf{then} $P_i^{\mathcal H}\gets P'$
  \If{source task \textbf{and} $\mathit{accept}$} \Comment{\textit{Skill Evolution}}
    \State \Call{DistillOrUpdate}{$\mathcal L_i,\mathcal M_i,P'$}
  \EndIf
\EndFor
\State \Return $P_i^{\mathcal H},\ \mathcal L\cup\mathcal L_i$
\end{algorithmic}
\end{algorithm}

%% file: experiments.tex
\section{Experiments}
We perform experiments in both simulation and the real world to investigate the following questions. \emph{(Q1)} How does SteeringRSI compare with state-of-the-art inference-time steering methods? \emph{(Q2)} Can SteeringRSI use deployment feedback to improve a frozen policy's performance over successive rollouts of the same task? \emph{(Q3)} What zero-shot success does SteeringRSI achieve on held-out tasks with inherited skills? \emph{(Q4)} Can steering skills acquired in simulation improve zero-shot task success on physical robots?

\begin{figure*}[t]
\centering
\includegraphics[width=\textwidth]{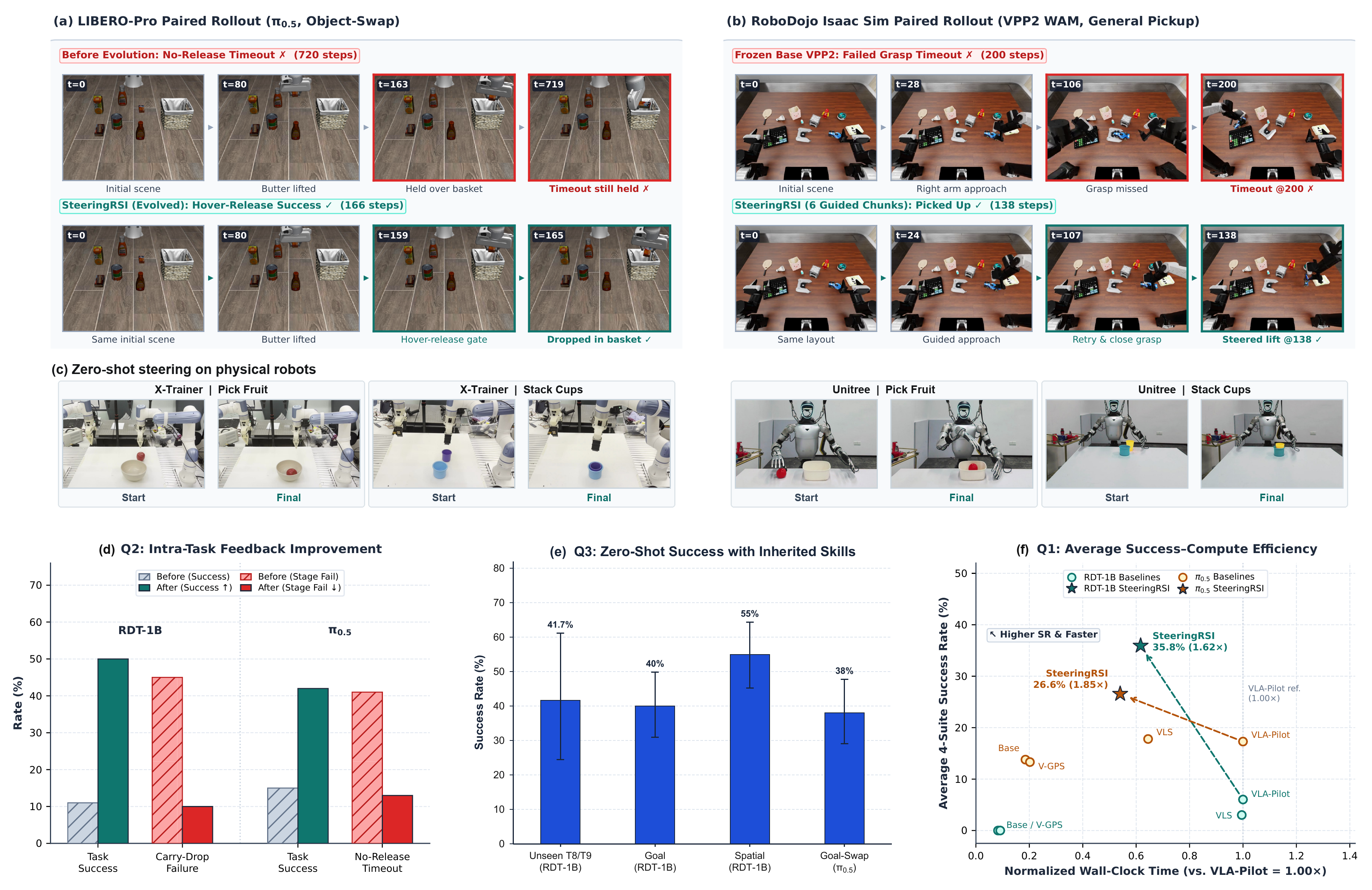}
\caption{Simulation and real-world results. \textbf{Q1 (b, f).} Paired VPP2 pickup rollouts and VLA success versus execution time relative to VLA-Pilot. \textbf{Q2 (a, d).} Feedback-driven revisions on Object-Swap, illustrated by a successful release. \textbf{Q3 (e).} Zero-shot success with inherited skills on held-out tasks and suites (95\% Wilson intervals). \textbf{Q4 (c).} Start and final states on X-Trainer (left) and Unitree (right).}
\label{fig:results}
\end{figure*}

\subsection{Experimental Setup}\label{sec:setup}
\textit{Policies and benchmarks.} We evaluate different steering methods on three generalist policies. RDT-1B \citep{rdt} and $\pi_{0.5}$ \citep{pi} are VLAs with diffusion and flow-matching action heads, respectively. VPP2 \citep{vpp} is a world--action model. We evaluate both VLAs on LIBERO-Pro \citep{pro} and VPP2 on RoboDojo \citep{dojo}.

\textit{Comparisons and metrics.} We compare SteeringRSI with the unsteered policy (Base), V-GPS \citep{vgps}, VLS \citep{vls}, and VLA-Pilot \citep{pilot}. Methods use matched seeds on the LIBERO-Pro suites and the same ten official layouts per RoboDojo task. Table~\ref{tab:performance} reports success rates and their unweighted average for each policy. For the two VLAs, we also compare wall-clock time relative to VLA-Pilot. For transfer, we measure target-task success before any target-task strategy revision.

\textit{Physical robots and tasks.} We evaluate frozen $\pi_{0.5}$ with SteeringRSI on the X-Trainer dual-arm platform and the Unitree humanoid. \emph{Pick Fruit} requires placing fruit in a container. \emph{Stack Cups} requires nesting one cup inside the other. Both robots use steering with either an empty library or skills acquired in simulation.

\input{results-table}
\subsection{Results}
\textit{Q1. SteeringRSI achieves the highest average success for all three policies.}
SteeringRSI achieves average success rates of 35.8\% on RDT-1B, 26.6\% on $\pi_{0.5}$, and 60.0\% on VPP2, exceeding the strongest baseline for each policy by 29.8, 8.8, and 30.0 percentage points, respectively (Table~\ref{tab:performance}). Across all four RDT-1B suites, the unsteered policy and V-GPS~\citep{vgps} both recorded 0\% success (Table~\ref{tab:performance}). When the initial proposals omit a feasible action, a value function can rank those proposals but cannot supply the missing action. Evolutionary Steering uses high-scoring proposals as parents for further search. With this procedure, SteeringRSI completed tasks in all four suites. With $\pi_{0.5}$, SteeringRSI exceeds the best baseline (VLS) by 24 percentage points on Object-Swap and 13 on Goal-Swap. On General Pickup, steered VPP2 succeeds on seven of ten layouts versus two for VLS. In the paired rollout, it recovers from a missed grasp on its second approach (Fig.~\ref{fig:results}b). RDT-1B and $\pi_{0.5}$ also run $1.62\times$ and $1.85\times$ faster with SteeringRSI than with VLA-Pilot, respectively (Fig.~\ref{fig:results}f).

\textit{Q2. Deployment feedback improves the frozen policy's success on the current task.}
Table~\ref{tab:performance} compares methods on Object-Swap (40\% success for RDT-1B with SteeringRSI). Figure~\ref{fig:results}d compares steering strategies before and after revision on the same suite, with 100 rollouts per condition. RDT-1B's transport drop rate falls from 45\% to 10\%, and task success rises from 11\% to 50\%. For $\pi_{0.5}$, timeouts without release fall from 41\% to 13\%, and task success rises from 15\% to 42\% (Fig.~\ref{fig:results}d). The same task thus exposed different bottlenecks. RDT-1B struggled to retain the object during transport, whereas $\pi_{0.5}$ struggled to release it. From the same initial state, $\pi_{0.5}$ carries the butter over the basket in both rollouts. With the original release rule, the robot times out at 720 steps. With the revised rule, it completes placement in 166 steps (Fig.~\ref{fig:results}a). Execution feedback thus helps SteeringRSI correct a recurring stage failure while keeping the policy weights fixed.

\textit{Q3. Zero-shot success with inherited steering skills.}
Before any target-task strategy update, RDT-1B with inherited steering skills succeeds in 10 of 24 rollouts (41.7\%) across held-out tasks T8 and T9. On the held-out LIBERO-Pro suites, RDT-1B achieves 40\% on Goal and 55\% on Spatial, and $\pi_{0.5}$ achieves 38\% on Goal-Swap (Fig.~\ref{fig:results}e). These results establish zero-shot performance for the full system with inherited skills.

\textit{Q4. Sim-to-real transfer of steering skills.}
We compared an empty library with simulation-derived skills, holding $\pi_{0.5}$ and the steering system fixed (Table~\ref{tab:physical}, Fig.~\ref{fig:results}c). On X-Trainer, zero-shot success rose from 5/10 to 9/10 on Pick Fruit and from 4/10 to 7/10 on Stack Cups. On Unitree, success rose from 3/10 to 6/10 and from 2/10 to 4/10 on the respective tasks. Pooled success rose from 14/40 (35\%) to 26/40 (65\%), a gain of 30 percentage points across the four robot--task combinations. These results show that steering experience acquired in simulation can guide execution from the start of physical deployment.

\section{Conclusion}
We introduced SteeringRSI, a self-improving system for steering frozen generalist robot policies across deployments. It evolves candidate actions, uses execution feedback to revise the steering strategy, and retains verified revisions as reusable skills. Across the policies evaluated in simulation, SteeringRSI achieved higher average task success than competing steering methods. Revising the strategy reduced recurring failures on later attempts at the same task. With inherited skills, SteeringRSI completed held-out tasks zero-shot. On both physical robots, more trials of each task succeeded with simulation-derived skills than with an empty library. Overall, SteeringRSI offers a path toward persistent deployment in which a generalist robot’s repertoire of steering skills can grow with experience for improved adaptation efficiency.

%% file: results-table.tex
\begin{table}[!t]
\centering
\caption{Simulation success (\%) on LIBERO-Pro (RDT-1B and $\pi_{0.5}$) and RoboDojo (VPP2). Bold indicates the best result in each row.}
\label{tab:performance}
\footnotesize
\setlength{\tabcolsep}{1.1pt}
\newcommand{\policyrow}[1]{\multicolumn{6}{@{}l@{}}{\cellcolor[gray]{.93}\hspace{2pt}\textbf{#1}}}
\begin{tabular*}{\columnwidth}{@{\extracolsep{\fill}}lrrrrr@{}}
\toprule
Task / Suite & Base & V-GPS & VLS & VLA-Pilot & Ours \\
\midrule
\policyrow{RDT-1B}\\
Object-Swap & 0.0 & 0.0 & 6.0 & 12.0 & \textbf{40.0} \\
Goal & 0.0 & 0.0 & 4.0 & 7.0 & \textbf{40.0} \\
Spatial & 0.0 & 0.0 & 1.0 & 5.0 & \textbf{55.0} \\
LIBERO-10 & 0.0 & 0.0 & 1.0 & 0.0 & \textbf{8.2} \\
\textbf{Average} & 0.0 & 0.0 & 3.0 & 6.0 & \textbf{35.8} \\
\midrule
\policyrow{\boldmath$\pi_{0.5}$}\\
Object-Swap & 1.0 & 0.0 & 18.0 & 12.0 & \textbf{42.0} \\
Goal-Swap & 19.0 & 15.0 & 25.0 & 21.0 & \textbf{38.0} \\
Spatial-Swap & 24.2 & 24.2 & 22.2 & \textbf{26.3} & 16.2 \\
LIBERO-10-Swap & 11.0 & \textbf{14.0} & 6.0 & 10.0 & 10.0 \\
\textbf{Average} & 13.8 & 13.3 & 17.8 & 17.3 & \textbf{26.6} \\
\midrule
\policyrow{VPP2}\\
General Pickup & 0.0 & 0.0 & 20.0 & 10.0 & \textbf{70.0} \\
Stack Bowls & 0.0 & 10.0 & 0.0 & 10.0 & \textbf{50.0} \\
Insert Tubes & \textbf{70.0} & \textbf{70.0} & 10.0 & \textbf{70.0} & 60.0 \\
\textbf{Average} & 23.3 & 26.7 & 10.0 & 30.0 & \textbf{60.0} \\
\bottomrule
\end{tabular*}
\par\medskip
\centering
\caption{Real-robot experiments. Entries report zero-shot successes in 10 trials per condition.}
\label{tab:physical}
\footnotesize
\setlength{\tabcolsep}{3pt}
\begin{tabular*}{\columnwidth}{@{\extracolsep{\fill}}llcc@{}}
\toprule
Robot & Task & Empty library & Sim.\ library \\
\midrule
X-Trainer & Pick Fruit & 5/10 & 9/10 \\
          & Stack Cups & 4/10 & 7/10 \\
\midrule
Unitree & Pick Fruit & 3/10 & 6/10 \\
        & Stack Cups & 2/10 & 4/10 \\
\bottomrule
\end{tabular*}
\end{table}

%% file: main.bbl
\begin{thebibliography}{21}
\providecommand{\natexlab}[1]{#1}
\providecommand{\url}[1]{\texttt{#1}}
\expandafter\ifx\csname urlstyle\endcsname\relax
  \providecommand{\doi}[1]{doi: #1}\else
  \providecommand{\doi}{doi: \begingroup \urlstyle{rm}\Url}\fi

\bibitem[Chen et~al.(2026)Chen, Chen, Li, Tang, Su, Lu, et~al.]{dojo}
Tianxing Chen, Yue Chen, Zixuan Li, Junyuan Tang, Kailun Su, Haoran Lu, et~al.
\newblock {RoboDojo: A Unified Sim-and-Real Benchmark for Comprehensive
  Evaluation of Generalist Robot Manipulation Policies}.
\newblock \emph{arXiv preprint arXiv:2607.04434}, 2026.

\bibitem[Dai et~al.(2025)Dai, Liu, Bai, Liu, Wang, Su, et~al.]{rover}
Mingtong Dai, Lingbo Liu, Yongjie Bai, Yang Liu, Zhouxia Wang, Rui Su, et~al.
\newblock {RoVer: Robot Reward Model as Test-Time Verifier for
  Vision-Language-Action Model}.
\newblock \emph{arXiv preprint arXiv:2510.10975}, 2025.

\bibitem[Ding et~al.(2026)Ding, Mi, Huang, Wang, Zhang, Hao, et~al.]{zetta}
Xin Ding, Liang Mi, Mingzhe Huang, Zixuan Wang, Chao Zhang, Zixu Hao, et~al.
\newblock {Zetta $\zeta$: An Efficient Closed-Loop Embodied Harness for
  Self-Evolving Physical Intelligence}.
\newblock \emph{arXiv preprint arXiv:2608.16590}, 2026.

\bibitem[Du and Song(2025)]{dynaguide}
Maximilian Du and Shuran Song.
\newblock {DynaGuide: Steering Diffusion Polices with Active Dynamic Guidance}.
\newblock In \emph{Advances in Neural Information Processing Systems}, 2025.

\bibitem[Guo et~al.(2026)Guo, Yan, Zhong, Zhang, Yang, Lu, et~al.]{vpp}
Yanjiang Guo, Haodong Yan, Zhide Zhong, Zhongru Zhang, Qingyuan Yang, Qingzhou
  Lu, et~al.
\newblock {Video Prediction Policy 2: Predict Better, Act Better}.
\newblock \emph{arXiv preprint arXiv:2610.10270}, 2026.

\bibitem[Huang et~al.(2026)Huang, Zhang, Chen, Li, Wang, Lyu, et~al.]{rax}
Runhan Huang, Xiangcheng Zhang, Haoyu Chen, Yitong Li, Yen-Jen Wang, Bohan Lyu,
  et~al.
\newblock {Scaling Online Exploration for Robot Agents}.
\newblock \emph{arXiv preprint arXiv:2610.22496}, 2026.

\bibitem[Kim et~al.(2024)Kim, Pertsch, Karamcheti, Xiao, Balakrishna, Nair,
  et~al.]{openvla}
Moo~Jin Kim, Karl Pertsch, Siddharth Karamcheti, Ted Xiao, Ashwin Balakrishna,
  Suraj Nair, et~al.
\newblock {OpenVLA: An Open-Source Vision-Language-Action Model}.
\newblock \emph{arXiv preprint arXiv:2406.09246}, 2024.

\bibitem[Li et~al.(2025)Li, Liu, Dong, Teng, Rouxel, Caldwell, and Chen]{pilot}
Zhuo Li, Junjia Liu, Zhipeng Dong, Tao Teng, Quentin Rouxel, Darwin Caldwell,
  and Fei Chen.
\newblock {Towards Deploying VLA without Fine-Tuning: Plug-and-Play
  Inference-Time VLA Policy Steering via Embodied Evolutionary Diffusion}.
\newblock \emph{arXiv preprint arXiv:2511.14178}, 2025.

\bibitem[Liu et~al.(2026)Liu, Singh, Xu, Duan, and Krishna]{vls}
Shuo Liu, Ishneet~Sukhvinder Singh, Yiqing Xu, Jiafei Duan, and Ranjay Krishna.
\newblock {VLS: Steering Pretrained Robot Policies via Vision-Language Models}.
\newblock In \emph{Conference on Robot Learning}, 2026.

\bibitem[Liu et~al.(2025)Liu, Wu, Li, Tan, Chen, Wang, et~al.]{rdt}
Songming Liu, Lingxuan Wu, Bangguo Li, Hengkai Tan, Huayu Chen, Zhengyi Wang,
  et~al.
\newblock {RDT-1B: a Diffusion Foundation Model for Bimanual Manipulation}.
\newblock In \emph{International Conference on Learning Representations}, 2025.

\bibitem[Lu et~al.(2026)Lu, Wu, Kou, Lin, Fu, Xiao, et~al.]{aspire}
Runyu Lu, Yubo Wu, Ethan Kou, Haotian Lin, Letian Fu, Wenli Xiao, et~al.
\newblock {ASPIRE: Agentic /Skills Discovery for Robotics}.
\newblock \emph{arXiv preprint arXiv:2607.00272}, 2026.

\bibitem[Nakamoto et~al.(2025)Nakamoto, Mees, Kumar, and Levine]{vgps}
Mitsuhiko Nakamoto, Oier Mees, Aviral Kumar, and Sergey Levine.
\newblock {Steering Your Generalists: Improving Robotic Foundation Models via
  Value Guidance}.
\newblock In \emph{Proceedings of the 8th Conference on Robot Learning}, volume
  270 of \emph{Proceedings of Machine Learning Research}, pages 4996--5013,
  2025.

\bibitem[{Physical Intelligence} et~al.(2025){Physical Intelligence}, Black,
  Brown, Darpinian, Dhabalia, Driess, et~al.]{pi}
{Physical Intelligence}, Kevin Black, Noah Brown, James Darpinian, Karan
  Dhabalia, Danny Driess, et~al.
\newblock {$\pi_{0.5}$: a Vision-Language-Action Model with Open-World
  Generalization}.
\newblock \emph{arXiv preprint arXiv:2504.16054}, 2025.

\bibitem[Tang et~al.(2026)Tang, Chen, Wagenmaker, Finn, and Levine]{frs}
Andy Tang, William Chen, Andrew Wagenmaker, Chelsea Finn, and Sergey Levine.
\newblock {Improving Robotic Generalist Policies via Flow Reversal Steering}.
\newblock \emph{arXiv preprint arXiv:2606.13675}, 2026.

\bibitem[Wagenmaker et~al.(2025)Wagenmaker, Nakamoto, Zhang, Park, Yagoub,
  Nagabandi, et~al.]{dsrl}
Andrew Wagenmaker, Mitsuhiko Nakamoto, Yunchu Zhang, Seohong Park, Waleed
  Yagoub, Anusha Nagabandi, et~al.
\newblock {Steering Your Diffusion Policy with Latent Space Reinforcement
  Learning}.
\newblock \emph{arXiv preprint arXiv:2506.15799}, 2025.

\bibitem[Wang et~al.(2026)Wang, Wu, Zhang, Wang, Shao, Luan, et~al.]{harness}
Xin Wang, Wenhao Wu, Menghao Zhang, Zhi Wang, Kun Shao, Jian Luan, et~al.
\newblock {HarnessPAI: An Evolving Harness for Physical AI}.
\newblock \emph{arXiv preprint arXiv:2609.29166}, 2026.

\bibitem[Wu et~al.(2025)Wu, Tian, Swamy, and Bajcsy]{forewarn}
Yilin Wu, Ran Tian, Gokul Swamy, and Andrea Bajcsy.
\newblock {From Foresight to Forethought: VLM-In-the-Loop Policy Steering via
  Latent Alignment}.
\newblock In \emph{Robotics: Science and Systems}, 2025.

\bibitem[Wu et~al.(2026)Wu, Si, Temel, Kroemer, and Bajcsy]{vital}
Yilin Wu, Zilin Si, Zeynep Temel, Oliver Kroemer, and Andrea Bajcsy.
\newblock {Inference-time Policy Steering via Vision and Touch}.
\newblock \emph{arXiv preprint arXiv:2606.14981}, 2026.

\bibitem[Yadav et~al.(2026)Yadav, Zhou, Wagenmaker, Pertsch, and
  Levine]{retain}
Yajat Yadav, Zhiyuan Zhou, Andrew Wagenmaker, Karl Pertsch, and Sergey Levine.
\newblock {Robust Finetuning of Vision-Language-Action Robot Policies via
  Parameter Merging}.
\newblock In \emph{International Conference on Learning Representations}, 2026.

\bibitem[Ye et~al.(2026)Ye, Ge, Zheng, Gao, Yu, Kurian, et~al.]{dreamzero}
Seonghyeon Ye, Yunhao Ge, Kaiyuan Zheng, Shenyuan Gao, Sihyun Yu, George
  Kurian, et~al.
\newblock {World Action Models are Zero-shot Policies}.
\newblock \emph{arXiv preprint arXiv:2602.15922}, 2026.

\bibitem[Zhou et~al.(2025)Zhou, Xu, Tie, Chen, Zhang, Chu, et~al.]{pro}
Xueyang Zhou, Yangming Xu, Guiyao Tie, Yongchao Chen, Guowen Zhang, Duanfeng
  Chu, et~al.
\newblock {LIBERO-PRO: Towards Robust and Fair Evaluation of
  Vision-Language-Action Models Beyond Memorization}.
\newblock \emph{arXiv preprint arXiv:2510.03827}, 2025.

\end{thebibliography}
